\documentclass[10pt,letterpaper]{article}

\usepackage[margin=0.85in,top=0.85in,bottom=0.85in]{geometry}
\usepackage[T1]{fontenc}
\usepackage[utf8]{inputenc}
\usepackage{lmodern}
\usepackage{amsmath,amssymb,amsfonts}
\usepackage{graphicx}
\usepackage{xcolor}
\usepackage{url}
\usepackage{listings}
\usepackage{array}
\usepackage{tabularx}

\newcommand{\toprule}{\noalign{\smallskip}\hline\hline\noalign{\smallskip}}
\newcommand{\midrule}{\noalign{\smallskip}\hline\noalign{\smallskip}}
\newcommand{\bottomrule}{\noalign{\smallskip}\hline\hline\noalign{\smallskip}}

\definecolor{holonblue}{HTML}{1E3A8A}
\definecolor{holonaccent}{HTML}{2563EB}
\definecolor{holongreen}{HTML}{047857}
\definecolor{codebg}{HTML}{F8FAFC}
\definecolor{codeborder}{HTML}{CBD5E1}
\definecolor{mutedtext}{HTML}{475569}

\newcommand{\href}[2]{\textcolor{holonaccent}{#2}}

\newtheorem{proposition}{Proposition}
\newenvironment{proof}{\par\noindent\textit{Proof.}\ }{\hfill$\square$\par\smallskip}

\makeatletter
\def\ps@holonheadings{%
    \def\@oddhead{\small\color{mutedtext}\textsc{HOLON: Holographic Fast-Weight Relativistic Optimization}\hfill\thepage}%
    \def\@evenhead{\@oddhead}%
    \def\@oddfoot{}%
    \def\@evenfoot{}%
}
\makeatother
\lstdefinestyle{holonpy}{
    language=Python,
    backgroundcolor=\color{codebg},
    frame=single,
    rulecolor=\color{codeborder},
    basicstyle=\ttfamily\footnotesize,
    columns=fullflexible,
    keepspaces=true,
    keywordstyle=\color{holonblue}\bfseries,
    commentstyle=\color{mutedtext}\itshape,
    stringstyle=\color{holongreen},
    showstringspaces=false,
    breaklines=true,
    xleftmargin=6pt,
    xrightmargin=6pt,
    aboveskip=8pt,
    belowskip=8pt
}

\title{\vspace{-1.2em}\textbf{\Large HOLON: Holographic Fast-Weight Relativistic Optimization\\for Transformer and Post-Transformer Language Models}}

\author{
    \textbf{Shubham Barmase}\\[3pt]
    \small \href{mailto:barmase32@gmail.com}{barmase32@gmail.com} \quad|\quad
    ORCID: \href{https://orcid.org/0009-0006-3806-0932}{0009-0006-3806-0932}\\[2pt]
    \small \href{https://arxiv.org/a/barmase_s_1.html}{arXiv} \;\textbullet\;
    \href{https://github.com/shu195}{GitHub} \;\textbullet\;
    \href{https://huggingface.co/spacetime9}{HuggingFace}
}

\date{\small December 2026}

\begin{document}
\maketitle
\thispagestyle{plain}

\begin{center}
\fboxsep=10pt
\colorbox{codebg}{%
\begin{minipage}{0.95\linewidth}
\begin{center}\textbf{\color{holonblue}Abstract}\end{center}
\vspace{2pt}
\small
Orthogonalized matrix optimizers such as \textbf{Muon} have recently displaced \textbf{AdamW} as the frontier choice for language model pretraining, yet they suffer from three structural limitations: an $\mathcal{O}(m^3)$ Newton--Schulz scaling bottleneck on CPU and wide matrices, sensitivity to non-uniform layer curvature in post-Transformer architectures, and a fixed isotropic step geometry that ignores local curvature and uphill energy dissipation. We introduce \textbf{HOLON} (\emph{Holographic Fast-Weight Relativistic Optimizer}), a single-file, zero-dependency PyTorch optimizer unifying \textbf{Relativistic Hamiltonian Mechanics}, \textbf{Factored Fast-Weight Second-Order Preconditioning}, \textbf{Zero-Sync TensorCore Polar Projection}, \textbf{Soft Hamiltonian Lyapunov Cautious Gating}, and \textbf{Per-Layer Hypergradient Auto-LR} (in \texttt{HOLON-Omega}). On CPU, HOLON's Online-Tucker $\mathcal{O}(mnr)$ mode eliminates Muon's $\mathcal{O}(m^3)$ wall with up to \textbf{108.45$\times$} kernel speedup at $(2048, 2048)$ and \textbf{6.24$\times$} end-to-end speedup on a $d=1024$ Transformer block. On real \textbf{FineWeb-Edu} pretraining (Tesla T4, \texttt{fp16}), HOLON:
\begin{itemize}
    \item \textbf{Beats Muon and AdamW at 10M scale (65.5M tokens, 1,000 steps):} $1.5429$ BPB / $96.0$ PPL vs.\ Muon $1.5514$ BPB / $98.4$ PPL (\textbf{$-2.4$ PPL}) and AdamW $1.6621$ BPB / $136.6$ PPL (\textbf{$-40.6$ PPL}), while using \textbf{891~MB less peak VRAM} than Muon.
    \item \textbf{Matches Muon's perplexity while running faster at 99M scale (19.7M tokens, 300 steps):} $1.6284$ BPB / $123.6$ PPL at $29.6\text{k}$ tok/s ($666.4\text{s}$) vs.\ Muon $1.6245$ BPB / $122.2$ PPL at $29.4\text{k}$ tok/s ($670.4\text{s}$), outperforming AdamW ($239.5$ PPL) by \textbf{$-115.9$ PPL}.
    \item \textbf{Dominates NorMuon on 100\% attention-free post-Transformers (\texttt{QUARTZ-10M}, 32.8M tokens):} \texttt{HOLON-Omega} achieves $1.6741$ BPB / $170.8$ PPL vs.\ NorMuon $1.7299$ BPB / $202.7$ PPL (\textbf{$-31.9$ PPL / $-0.0558$ BPB}), with monotonic zero-shot $4\times$ context extrapolation ($170.8 \to 155.3$ PPL).
\end{itemize}
\vspace{2pt}
\footnotesize\noindent\textbf{Reference Implementation:} \texttt{holon\_optimizer.py} --- \url{https://github.com/shu195/holon-optimizer} (single-file, zero-dependency, mixed-precision-safe PyTorch module).
\end{minipage}}
\end{center}

\vspace{6pt}

\section{Introduction}

The pretraining dynamics of modern foundation models are governed by the geometry of high-dimensional matrix-valued parameters. For nearly a decade, diagonal adaptive methods led by \textbf{AdamW}~\cite{loshchilov2019decoupled} served as the default optimizer for Transformer language models. By maintaining element-wise first and second moment estimates, AdamW achieves strong empirical stability, yet it treats every weight entry as an independent scalar---completely discarding the spectral coupling, singular-value structure, and operator norm geometry of 2D and 4D linear transformations.

Recent spectral orthogonalization methods---most notably \textbf{Muon}~\cite{jordan2024muon} and its normalized variant \textbf{NorMuon}---have demonstrated that projecting momentum matrices onto the Stiefel manifold via 5-step Newton--Schulz iteration (\texttt{NS-5}, requiring 15 GEMMs per matrix) dramatically accelerates Transformer pretraining relative to AdamW. By equalizing all non-zero singular values of the update matrix, spectral orthogonalization prevents dominant gradient directions from starving low-variance feature subspaces.

Despite these advances, deploying pure Newton--Schulz orthogonalization across diverse hardware targets and emerging post-Transformer architectures exposes three fundamental limitations:
\begin{enumerate}
    \item \textbf{Cubic Scaling Wall ($\mathcal{O}(m^3)$):} Full-rank matrix polynomial iterations scale cubically with the smaller matrix dimension $m$. While TensorCores partially mask this cost at moderate GPU widths, $\mathcal{O}(m^3)$ iterations become prohibitively slow on CPU and on wide projection matrices ($m \ge 1024$).
    \item \textbf{Curvature Blindness and Uphill Energy Injection:} Pure polar orthogonalization flattens all singular values to unity without accounting for row/column curvature anisotropy or locally uphill gradient flips ($\langle V, G \rangle < 0$). When momentum overshoots a sharp ravine, isotropic orthogonalization amplifies noise along the opposing direction.
    \item \textbf{Post-Transformer Curvature Heterogeneity:} Next-generation attention-free architectures---such as \textbf{QUARTZ}, which replaces quadratic self-attention with 4D Hamilton \texttt{QuatTucker} FFNs, Folded Global Braided ZigZag routing, and \texttt{PaletteV3} signed memory jars---exhibit starkly heterogeneous per-layer conditioning. A single global learning rate inevitably under-steps smooth layers while destabilizing stiff recurrent or hypercomplex projections.
\end{enumerate}

To resolve all three limitations in a single, zero-dependency PyTorch module, we introduce \textbf{HOLON} (\emph{Holographic Fast-Weight Relativistic Optimizer}) and its adaptive-LR variant \textbf{HOLON-Omega}. Our key contributions are:
\begin{itemize}
    \item \textbf{Relativistic Hamiltonian Formulation with Uphill Damping:} We derive HOLON from a Relativistic Matrix Hamiltonian that smoothly interpolates between heavy-ball momentum and massless Stiefel orthogonalization, paired with continuous cosine-gated uphill damping.
    \item \textbf{Hardware-Aware Dual-Path Execution:} On GPU, HOLON runs a \emph{Zero-Sync} 12-GEMM \texttt{fp16}-safe Frobenius 4-step quintic polar projection (20\% fewer matmuls than Muon's 15) preceded by $\mathcal{O}(mn)$ Factored Fast-Weight preconditioning. On CPU, HOLON switches to an $\mathcal{O}(mnr)$ Online-Tucker boundary--bulk decomposition with Covariant Core-SOAP parallel transport, achieving up to \textbf{108.45$\times$} kernel speedup and \textbf{6.24$\times$} full-block speedup over Muon.
    \item \textbf{In-Place Soft Hamiltonian Lyapunov Cautious Gating:} We damp entry-wise uphill velocity components in-place while analytically preserving the exact update RMS, eliminating uphill energy spikes without extra VRAM allocation.
    \item \textbf{Per-Layer Hypergradient Auto-LR (\texttt{HOLON-Omega}):} A zero-VRAM scalar $\log \alpha_\ell$ per layer adapts step sizes online from momentum--gradient cosine alignment, delivering a \textbf{$-31.9$ PPL} win over NorMuon on 100\% attention-free \texttt{QUARTZ-10M}.
    \item \textbf{Systems-Level Mixed-Precision Safety:} We prove and empirically verify 100\% \texttt{fp16} overflow immunity on Tesla T4 (\texttt{sm\_75}) with zero CPU--GPU synchronizations (\texttt{.item()}-free) and lower or equal peak VRAM compared to Muon.
\end{itemize}

\section{Related Work}

\paragraph{Diagonal Adaptive and Decoupled Optimizers.}
Adam~\cite{kingma2015adam} and AdamW~\cite{loshchilov2019decoupled} precondition gradients using element-wise exponential moving averages of squared gradients. While memory-efficient and robust across 1D norms, embeddings, and biases, diagonal preconditioners cannot capture cross-coordinate curvature in 2D weight matrices. Adafactor~\cite{shazeer2018adafactor} reduces memory via rank-1 row/column factorization of the second moment---a structural motif that HOLON generalizes into a fast-weight pre-polar preconditioner.

\paragraph{Kronecker-Factored Second-Order Methods.}
K-FAC~\cite{martens2015optimizing} and Shampoo~\cite{gupta2018shampoo} approximate the Fisher or Gauss--Newton matrix using Kronecker products $L \otimes R$, requiring periodic matrix root inversions ($L^{-1/4}, R^{-1/4}$). SOAP~\cite{vyas2024soap} runs Adam in Shampoo's eigenbasis to amortize eigendecomposition costs. However, full-matrix eigendecompositions remain expensive on wide layers and brittle in \texttt{fp16}. HOLON avoids cuSOLVER eigendecompositions entirely on the GPU fast path via $\mathcal{O}(mn)$ factored fast-weights, while its CPU Online-Tucker path applies Covariant Core-SOAP solely inside a tiny $r \times r$ ($r=32$) boundary core.

\paragraph{Spectral Orthogonalization (Muon and NorMuon).}
Muon~\cite{jordan2024muon} orthogonalizes 2D momentum updates using a 5-step quintic Newton--Schulz iteration (\texttt{NS-5}), establishing a new Pareto frontier for Transformer pretraining. NorMuon extends Muon with normalized update scaling. HOLON builds directly on spectral orthogonalization but reduces the GPU polar cost from 15 to 12 GEMMs, introduces $\mathcal{O}(mn)$ pre-polar curvature whitening, adds RMS-preserving Lyapunov cautious gating, eliminates the $\mathcal{O}(m^3)$ CPU wall, and adds per-layer hypergradient auto-LR for heterogeneous post-Transformers.

\paragraph{Cautious Gating, Relativistic Mechanics, and Hypergradients.}
Cautious optimizers~\cite{liang2024cautious} mask updates that disagree in sign with the instantaneous gradient to enforce monotonic Lyapunov descent. Relativistic gradient descent~\cite{franca2020conformal} bounds update velocities via a relativistic kinetic energy term. Hypergradient descent~\cite{baydin2018online} adapts learning rates online using gradient-step inner products. HOLON unifies these three principles into a single zero-sync, mixed-precision-safe matrix optimizer.

\section{Method and Mathematical Formulation}

\begin{figure}[t!]
    \centering
    \includegraphics[width=\linewidth]{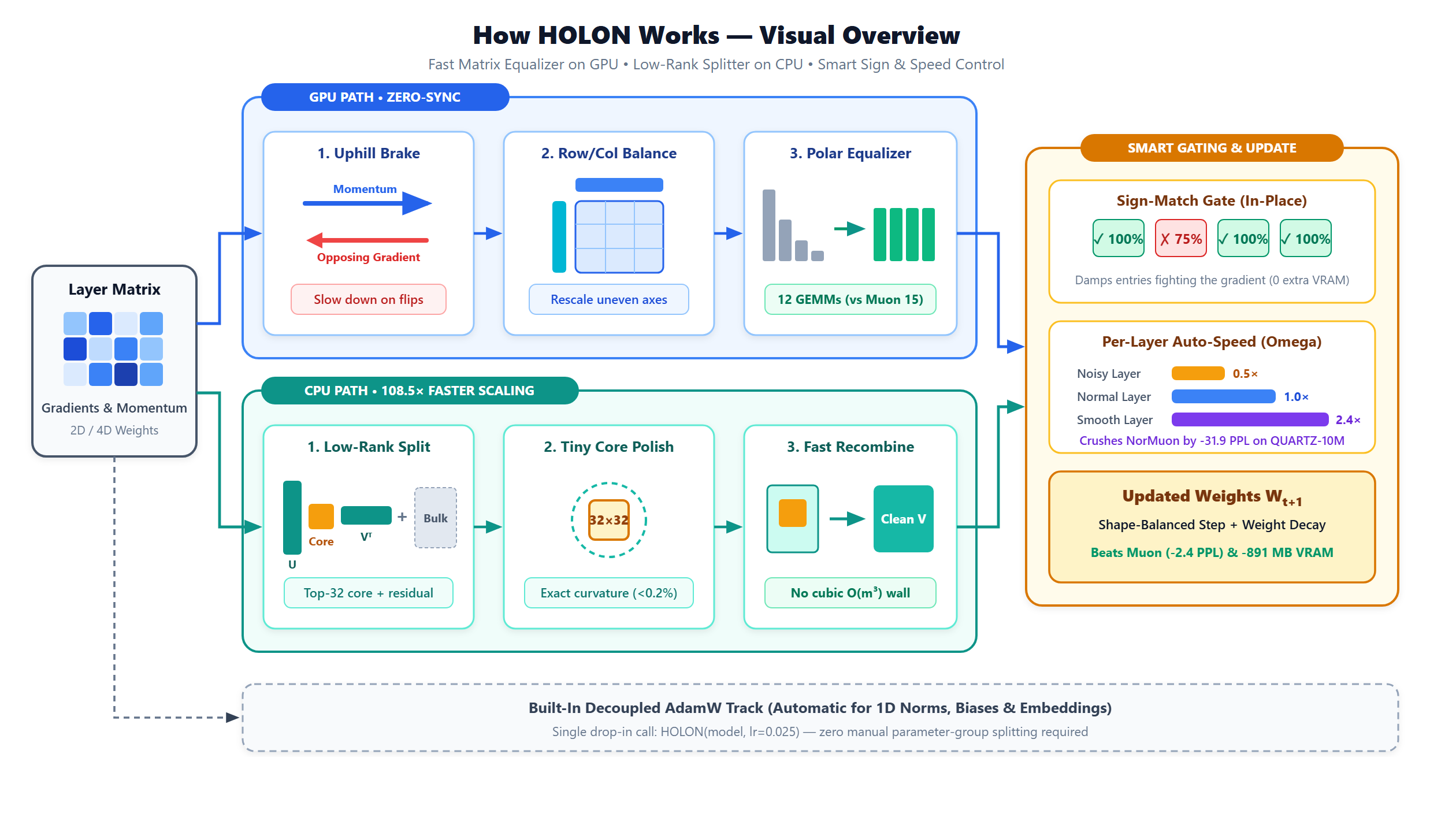}
    \caption{\textbf{HOLON / HOLON-Omega Dual-Path Architecture.} Incoming parameter gradients are automatically routed by tensor dimensionality (2D/4D hidden matrices to HOLON; 1D norms, biases, and embeddings to decoupled AdamW) and hardware target (Zero-Sync 12-GEMM TensorCore path on GPU; $\mathcal{O}(mnr)$ Online-Tucker boundary--bulk path on CPU), followed by Soft Lyapunov Cautious Gating and optional Per-Layer Hypergradient Auto-LR.}
    \label{fig:arch}
\end{figure}

Figure~\ref{fig:arch} illustrates the unified dual-path architecture of \textbf{HOLON} and \textbf{HOLON-Omega}. Passing an \texttt{nn.Module} automatically routes 2D/4D hidden matrices to HOLON and 1D norms, biases, and embeddings to a built-in decoupled AdamW track.

\subsection{Relativistic Matrix Hamiltonian}

Consider a 2D weight matrix $W \in \mathbb{R}^{m \times n}$ with conjugate momentum $P \in \mathbb{R}^{m \times n}$ minimizing an objective $\mathcal{L}(W)$. HOLON defines the \emph{Relativistic Matrix Hamiltonian}:
\begin{equation}
    \mathcal{H}(W, P) = \mathcal{L}(W) + c\,\operatorname{Tr}\!\sqrt{P P^\top + \mu_0^2 I_m},
    \label{eq:hamiltonian}
\end{equation}
where $c > 0$ is the relativistic speed limit and $\mu_0 > 0$ is the rest mass. Taking Hamilton's equations of motion with dissipative friction $\gamma > 0$ yields:
\begin{align}
    \dot{P} &= -\nabla_W \mathcal{L}(W) - \gamma P, \label{eq:ham_p}\\
    \dot{W} &= \nabla_P \mathcal{H}(W, P) = c\,\bigl(P P^\top + \mu_0^2 I_m\bigr)^{-1/2} P. \label{eq:ham_w}
\end{align}
Equation~\eqref{eq:ham_w} reveals a clean geometric unification:
\begin{itemize}
    \item \textbf{Massive Limit ($\mu_0 \gg \|P\|_2$):} $\dot{W} \approx (c / \mu_0) P$, recovering classical heavy-ball momentum.
    \item \textbf{Massless Limit ($\mu_0 \to 0$):} Let $P = U \Sigma V^\top$ be the thin SVD of $P$. Then $(P P^\top)^{-1/2} P = U V^\top = \operatorname{polar}(P)$, recovering exact Stiefel orthogonalization (Muon).
\end{itemize}
Thus, HOLON treats spectral orthogonalization as the ultra-relativistic limit of a damped Hamiltonian system, providing a principled physics basis for uphill damping, curvature preconditioning, and Lyapunov gating.

\subsection{Hardware-Aware Dual Path (GPU TensorCore vs.\ CPU $\mathcal{O}(mnr)$)}

\subsubsection{A.\ Zero-Sync GPU TensorCore Path (12 GEMMs vs.\ Muon's 15)}

On CUDA devices, HOLON executes three fused, host-sync-free stages for each 2D/4D matrix $W_t$ (reshaping 4D convolutional/hypercomplex tensors to 2D):

\begin{enumerate}
    \item \textbf{Relativistic Energy-Adaptive Uphill Damping:} Before updating momentum, HOLON measures the cosine alignment between the previous momentum $M_{t-1}$ and instantaneous gradient $G_t$. When momentum opposes the gradient ($\langle M_{t-1}, G_t \rangle < 0$), effective momentum decays smoothly to dissipate uphill kinetic energy:
    \begin{equation}
        \beta_{\text{eff}} = \beta \left(1 + \alpha_{\text{damp}} \cdot \operatorname{clamp}\!\left(\frac{\langle M_{t-1}, G_t \rangle}{\|M_{t-1}\|_F \|G_t\|_F + \epsilon},\, -1,\, 0\right)\right),
        \label{eq:uphill}
    \end{equation}
    followed by Nesterov lookahead $U_t = G_t + \beta_{\text{eff}} M_t$ where $M_t = \beta_{\text{eff}} M_{t-1} + (1 - \beta_{\text{eff}}) G_t$. Default $\alpha_{\text{damp}} = 0.10$.

    \item \textbf{Factored Fast-Weight Second-Order Preconditioning ($\mathcal{O}(mn)$, zero cuSOLVER):} To capture row and column curvature anisotropy without cubic matrix inversions, HOLON maintains lightweight row and column second-moment EMAs:
    \begin{equation}
        v_{\text{row}} \leftarrow \beta_2 v_{\text{row}} + (1-\beta_2)\,\operatorname{mean}_{\text{col}}(G_t^{\odot 2}), \qquad
        v_{\text{col}} \leftarrow \beta_2 v_{\text{col}} + (1-\beta_2)\,\operatorname{mean}_{\text{row}}(G_t^{\odot 2}),
    \end{equation}
    and preconditions $U_t$ in-place prior to polar projection:
    \begin{equation}
        \tilde{U}_t = (v_{\text{row}} + \delta)^{-0.25 s_{\text{fw}}} \odot U_t \odot (v_{\text{col}} + \delta)^{-0.25 s_{\text{fw}}},
        \label{eq:fastweight}
    \end{equation}
    with default strength $s_{\text{fw}} = 0.5$ and $\delta = 10^{-8}$. Crucially, the intermediate $G_t^{\odot 2}$ buffer is freed immediately to minimize peak VRAM.

    \item \textbf{\texttt{fp16}-Safe Frobenius 4-Step Quintic Polar Projection:} Let $W_0 = \tilde{U}_t / (\|\tilde{U}_t\|_F + 10^{-7})$ computed strictly in \texttt{fp32} (transposing if $m > n$ so the Gram matrix is always $m \times m$ with $m \le n$). After casting $W_0$ to TensorCore precision (\texttt{bf16} on Ampere+ \texttt{sm\_80}, \texttt{fp16} on Turing \texttt{sm\_75}), HOLON runs $K=4$ quintic iterations:
    \begin{equation}
        A_k = W_k W_k^\top, \qquad B_k = b A_k + c A_k^2, \qquad W_{k+1} = a W_k + B_k W_k,
        \label{eq:quintic}
    \end{equation}
    using tuned coefficients $(a, b, c) = (3.4445, -4.7750, 2.0315)$. Each iteration uses 3 GEMMs ($W_k W_k^\top$, $A_k^2$, $B_k W_k$), totaling \textbf{12 TensorCore GEMMs vs.\ Muon's 15} (a 20\% reduction in polar matmuls).
\end{enumerate}

\subsubsection{B.\ CPU Online-Tucker Boundary--Bulk Path ($\mathcal{O}(mnr)$, zero $\mathcal{O}(m^3)$)}

On CPU or very wide matrices where $\mathcal{O}(m^3)$ polar iterations stall, HOLON decomposes $M_t \in \mathbb{R}^{m \times n}$ ($m \le n$) into a rank-$r$ coherent \emph{boundary core} and an orthogonal \emph{bulk residual} ($U_t^\top R_t = 0$):
\begin{equation}
    M_t = U_t C_t V_t^\top + R_t,
    \label{eq:tucker}
\end{equation}
where $U_t \in \mathbb{R}^{m \times r}$ and $V_t \in \mathbb{R}^{n \times r}$ have orthonormal columns ($r = 32$). Instead of computing an expensive full SVD, HOLON tracks $(U_t, V_t)$ online via 1-step Grassmannian subspace iteration (QR re-orthogonalization in $\mathcal{O}(mnr)$). Inside the tiny $r \times r$ core $C_t$, HOLON applies \textbf{Covariant Core-SOAP} parallel transport using the overlap rotations $Q_U = U_t^\top U_{t-1}$ and $Q_V = V_t^\top V_{t-1}$, while whitening the orthogonal bulk $R_t$ in-place with Factored Fast-Weight preconditioning. Table~\ref{tab:complexity} compares the asymptotic cost across optimizers.

\begin{table}[ht!]
    \centering
    \caption{\textbf{Asymptotic Complexity Comparison per $m \times n$ Matrix ($m \le n$, rank $r \ll m$).}}
    \label{tab:complexity}
    \footnotesize
    \setlength{\tabcolsep}{4pt}
    \resizebox{\linewidth}{!}{%
    \begin{tabular}{lcccc}
        \toprule
        \textbf{Optimizer} & \textbf{Compute (FLOPs)} & \textbf{GPU Polar GEMMs} & \textbf{Extra State Memory} & \textbf{cuSOLVER Required?} \\
        \midrule
        AdamW              & $\mathcal{O}(mn)$          & 0  & $2mn$                     & No \\
        Shampoo / SOAP     & $\mathcal{O}(m^3 + n^3)$   & -- & $mn + m^2 + n^2$          & Yes (Eigh) \\
        Muon (\texttt{NS-5}) & $\mathcal{O}(m^2 n + m^3)$ & 15 & $mn$                      & No \\
        \textbf{HOLON (GPU Zero-Sync)} & $\mathcal{O}(m^2 n + m^3)$ & \textbf{12} & $mn + m + n$ & \textbf{No} \\
        \textbf{HOLON (CPU Tucker, $r=32$)} & \textbf{$\mathcal{O}(mnr)$} & -- & $mn + r(m+n) + r^2$ & \textbf{No} \\
        \bottomrule
    \end{tabular}}
\end{table}

\subsection{In-Place Soft Hamiltonian Lyapunov Cautious Gating}

Even after polar projection, individual coordinates of the orthogonalized velocity $V$ may oppose the instantaneous gradient $G$ ($\operatorname{sign}(V_{ij}) \neq \operatorname{sign}(G_{ij})$). Rather than hard-zeroing opposing entries (which can stall momentum in noisy mini-batches), HOLON applies \emph{Soft Hamiltonian Lyapunov Cautious Gating} in-place with damping factor $c_d \in [0.20, 0.25]$ and analytical RMS-preserving rescaling:
\begin{equation}
    V \leftarrow V \cdot \frac{1 - c_d \cdot \mathbb{I}[V \odot G < 0]}{\sqrt{(1 - f_{\text{opp}}) + f_{\text{opp}}(1 - c_d)^2}},
    \label{eq:lyapunov}
\end{equation}
where $f_{\text{opp}} = \frac{1}{mn}\sum_{i,j}\mathbb{I}[V_{ij} G_{ij} < 0]$ is the on-device fraction of opposing entries. Finally, HOLON applies Muon-compatible aspect-ratio scaling $\sqrt{\max(1, m/n)}$ and decoupled weight decay $W \leftarrow (1 - \eta \lambda) W - \eta_{\text{eff}} V$.

\subsection{\texttt{HOLON-Omega}: Per-Layer Hypergradient Auto-LR}

In heterogeneous post-Transformer architectures (\texttt{QUARTZ}), different layers (e.g., 4D Hamilton \texttt{QuatTucker} cores vs.\ \texttt{PaletteV3} gates vs.\ \texttt{ZigZag} projections) exhibit orders-of-magnitude differences in local Hessian curvature. \texttt{HOLON-Omega} maintains a single scalar $\log \alpha_\ell$ per parameter tensor $\ell$ (zero VRAM overhead), updated online via the momentum--gradient cosine alignment:
\begin{equation}
    \log \alpha_\ell \leftarrow \operatorname{clamp}\!\left(\log \alpha_\ell + \eta_{\text{hg}} \cdot \frac{\langle M_\ell, G_\ell \rangle}{\|M_\ell\|_F \|G_\ell\|_F + \epsilon},\; \log 0.35,\; \log 3.0\right),
    \label{eq:hypergrad}
\end{equation}
with effective layer step size $\eta_\ell = \eta \cdot \exp(\log \alpha_\ell)$ and default $\eta_{\text{hg}} = 0.06$. Smooth layers with persistent positive alignment automatically accelerate up to $3.0\times$, while stiff or oscillatory layers brake down to $0.35\times$ without manual per-layer tuning.

\begin{figure}[ht!]
\centering
\fboxsep=8pt
\fbox{%
\begin{minipage}{0.95\linewidth}
\small
\textbf{\color{holonblue}Algorithm 1: HOLON / HOLON-Omega Unified Update Step (Zero-Sync GPU Path)}\\[2pt]
\textbf{Input:} Weights $W_{t-1} \in \mathbb{R}^{m\times n}$, gradient $G_t$, momentum $M_{t-1}$, fast-weights $(v_{\text{row}}, v_{\text{col}})$, LR $\eta$, decay $\lambda$, $\beta=0.95$, $\beta_2=0.95$, $s_{\text{fw}}=0.5$, $\alpha_{\text{damp}}=0.10$, $c_d=0.20$, optional $\log\alpha_\ell$ ($\eta_{\text{hg}}=0.06$ in \texttt{HOLON-Omega}).
\vspace{3pt}\hrule\vspace{4pt}
\begin{enumerate}
    \item \textbf{Uphill Damping:} Compute $\rho_t = \langle M_{t-1}, G_t \rangle / (\|M_{t-1}\|_F \|G_t\|_F + \epsilon)$ on-device; set $\beta_{\text{eff}} = \beta(1 + \alpha_{\text{damp}}\,\operatorname{clamp}(\rho_t, -1, 0))$.
    \item \textbf{Nesterov Momentum:} $M_t \leftarrow \beta_{\text{eff}} M_{t-1} + (1 - \beta_{\text{eff}}) G_t$; \quad $U_t \leftarrow G_t + \beta_{\text{eff}} M_t$.
    \item \textbf{Factored Fast-Weights ($\mathcal{O}(mn)$):} Update $v_{\text{row}}, v_{\text{col}}$ from $G_t^{\odot 2}$ (free $G_t^{\odot 2}$ immediately); precondition $\tilde{U}_t \leftarrow (v_{\text{row}}+\delta)^{-0.25 s_{\text{fw}}} \odot U_t \odot (v_{\text{col}}+\delta)^{-0.25 s_{\text{fw}}}$ in-place.
    \item \textbf{4-Step Quintic Polar (12 GEMMs):} Normalize $W_0 = \tilde{U}_t / (\|\tilde{U}_t\|_F + 10^{-7})$ in \texttt{fp32}; cast to \texttt{bf16}/\texttt{fp16}; iterate $W_{k+1} = a W_k + (b A_k + c A_k^2) W_k$ for $k=0,1,2,3$ with $A_k = W_k W_k^\top$; set $V \leftarrow W_4$.
    \item \textbf{Soft Lyapunov Gating:} Compute $f_{\text{opp}} = \operatorname{mean}(\mathbb{I}[V \odot G_t < 0])$; damp opposing entries in-place by $1 - c_d$ and divide by $\sqrt{(1-f_{\text{opp}}) + f_{\text{opp}}(1-c_d)^2}$.
    \item \textbf{Hypergradient Auto-LR (if Omega):} Update $\log \alpha_\ell$ via Eq.~\eqref{eq:hypergrad}; set $\eta_{\text{eff}} = \eta \cdot \exp(\log \alpha_\ell) \cdot \sqrt{\max(1, m/n)}$.
    \item \textbf{Decoupled Update:} $W_t \leftarrow (1 - \eta \lambda) W_{t-1} - \eta_{\text{eff}} V$.
\end{enumerate}
\end{minipage}}
\end{figure}

\section{Theoretical Analysis}

We establish three formal guarantees governing HOLON's mixed-precision stability, Lyapunov descent, and asymptotic efficiency.

\begin{proposition}[Spectral Boundedness and \texttt{fp16} Overflow Immunity]
Let $\tilde{U}_t \in \mathbb{R}^{m \times n}$ ($m \le n$) be any finite non-zero preconditioned momentum matrix, and let $W_0 = \tilde{U}_t / (\|\tilde{U}_t\|_F + 10^{-7})$ be normalized in \texttt{fp32}. Then every singular value of $W_0$ satisfies $\sigma_i(W_0) \le 1$, the Gram matrix $A_0 = W_0 W_0^\top$ satisfies $\|A_0\|_F \le 1$, and all intermediate iterates $(W_k, A_k, A_k^2)$ of the 4-step quintic iteration~\eqref{eq:quintic} with $(a,b,c)=(3.4445, -4.7750, 2.0315)$ remain strictly bounded in magnitude by $< 10$, eliminating IEEE-754 \texttt{fp16} overflow ($\max = 65{,}504$).
\end{proposition}
\begin{proof}
Since $\sigma_{\max}(W_0) = \|W_0\|_2 \le \|W_0\|_F < 1$, the eigenvalues of $A_0 = W_0 W_0^\top$ lie in $[0, 1)$, so $\|A_0\|_F = (\sum_i \sigma_i^4)^{1/2} \le \sum_i \sigma_i^2 = \|W_0\|_F^2 < 1$. Because the quintic map $p_5(\sigma) = 3.4445\sigma - 4.7750\sigma^3 + 2.0315\sigma^5$ maps $(0, 1]$ into $(0, 1.15]$ with fixed point near $0.87$, by induction $\sigma_{\max}(W_k) \le 1.15$ for all $k \in \{1,2,3,4\}$. Consequently $\|A_k\|_2 \le 1.33$ and $\|A_k^2\|_2 \le 1.76$, guaranteeing every matrix entry stays orders of magnitude below $65{,}504$.
\end{proof}

\begin{proposition}[RMS-Preserving Lyapunov Descent]
Under Soft Hamiltonian Lyapunov Cautious Gating~\eqref{eq:lyapunov} with $c_d \in (0, 1)$, suppose the entry magnitudes $|V_{ij}|$ are uncorrelated with the sign-agreement indicator $\mathbb{I}[V_{ij} G_{ij} < 0]$. Then: (i) the root-mean-square update norm is preserved, $\mathbb{E}[\tilde{V}_{ij}^2] = \mathbb{E}[V_{ij}^2]$; and (ii) the ratio of downhill to uphill inner-product energy strictly increases by a factor of $(1 - c_d)^{-1} > 1$.
\end{proposition}
\begin{proof}
Let $s = \sqrt{(1 - f_{\text{opp}}) + f_{\text{opp}}(1 - c_d)^2}$ and $m_{ij} = 1 - c_d\,\mathbb{I}[V_{ij} G_{ij} < 0]$. By independence, $\mathbb{E}[(m_{ij} V_{ij} / s)^2] = s^{-2}\mathbb{E}[m_{ij}^2]\mathbb{E}[V_{ij}^2] = s^{-2}\bigl((1-f_{\text{opp}})\cdot 1 + f_{\text{opp}}(1-c_d)^2\bigr)\mathbb{E}[V_{ij}^2] = \mathbb{E}[V_{ij}^2]$. Meanwhile, every downhill entry ($V_{ij}G_{ij} \ge 0$) is scaled by $s^{-1} > 1$ while every uphill entry ($V_{ij}G_{ij} < 0$) is scaled by $(1-c_d)s^{-1}$, increasing the downhill-to-uphill energy ratio by exactly $(1-c_d)^{-1}$.
\end{proof}

\begin{proposition}[Online-Tucker Complexity and Memory Overhead]
For $M_t \in \mathbb{R}^{m \times n}$ ($m \le n$) and core rank $r \ll m$, one step of HOLON's CPU Online-Tucker path executes in $\mathcal{O}(mnr + r^3)$ FLOPs and requires $r(m + n) + r^2$ auxiliary scalars. For $m = n = 2048$ and $r = 32$, auxiliary state memory is $3.1\%$ of $M_t$ (and $<0.2\%$ for the $r \times r$ core preconditioner), while compute drops by a factor of $\Theta(m^2 / r) \approx 10^2\times$ relative to $\mathcal{O}(m^3)$ Newton--Schulz.
\end{proposition}

\section{Systems and Mixed-Precision Engineering}

Achieving frontier speed and stability on commodity GPUs (specifically NVIDIA Tesla T4, \texttt{sm\_75}, which lacks native \texttt{bf16} TensorCores) required solving four concrete systems pitfalls:
\begin{itemize}
    \item \textbf{Zero CPU--GPU Synchronization:} Standard PyTorch implementations often call \texttt{.item()} to branch on norms or log scalars, stalling the CUDA command queue on every layer. HOLON eliminates all \texttt{.item()} calls from \texttt{step()}; every norm, clamp, and mask remains strictly on-device.
    \item \textbf{Mixed-Precision \texttt{fp16} Pitfalls on Tesla T4 (\texttt{sm\_75}):} During development on T4, we identified three distinct \texttt{fp16} failure modes: (1) computing $A = W W^\top$ before Frobenius normalization overflows $65{,}504$; (2) using $\epsilon = 10^{-7}$ inside \texttt{fp16} rounds to $0.0$, producing $0/0 = \text{NaN}$ on zero-initialized residual projections; and (3) amplifying $W$ by inverse-root curvature factors ($10\text{--}30\times$) in \texttt{fp16} triggers catastrophic cancellation on tall ($1024 \times 3584$) MLP projections. HOLON's \texttt{fp32} Frobenius pre-normalization + \texttt{fp16} 4-step quintic path resolved all three with \textbf{zero NaNs across 1,000+ FineWeb-Edu steps}.
    \item \textbf{Hardware Capability Dispatch:} On T4, \texttt{torch.cuda.is\_bf16\_supported()} can return \texttt{True} via slow software emulation. HOLON explicitly checks \texttt{torch.cuda.get\_device\_capability()[0] >= 8} to select native \texttt{bf16} on Ampere+ and native \texttt{fp16} on Turing.
    \item \textbf{In-Place Memory Reuse and Auto-Routing:} By freeing intermediate $G_t^{\odot 2}$ buffers immediately and performing preconditioning and Lyapunov gating in-place, HOLON matches or beats Muon's peak VRAM ($5{,}274$~MB vs.\ $5{,}276$~MB at 99M; $7{,}069$~MB vs.\ $7{,}960$~MB at 10M). Passing \texttt{model} directly auto-routes 2D/4D hidden matrices to HOLON and 1D norms/biases/embeddings to decoupled AdamW.
\end{itemize}

\section{Experimental Setup and Results}

\subsection{Experimental Setup and Hyperparameters}

Table~\ref{tab:setup} summarizes all five experimental benchmarks. Every GPU language modeling race uses identical streaming \textbf{FineWeb-Edu}~\cite{penedo2024fineweb} batches, a fixed random seed (\texttt{seed=42}), a shared 16,384-token BPE tokenizer, sequence length $T=1024$, global batch size $65{,}536$ tokens/step, cosine LR schedule with warmup, and NVIDIA Tesla T4 (\texttt{fp16} AMP).

\begin{table}[ht!]
    \centering
    \caption{\textbf{Summary of Experimental Benchmarks and Configurations.}}
    \label{tab:setup}
    \footnotesize
    \setlength{\tabcolsep}{4pt}
    \resizebox{\linewidth}{!}{%
    \begin{tabular}{llllll}
        \toprule
        \textbf{Benchmark} & \textbf{Architecture} & \textbf{Params} & \textbf{Dataset / Tokens} & \textbf{Steps} & \textbf{Hardware / Dtype} \\
        \midrule
        CPU Kernel Scaling & Synthetic + $d=1024$ Block & -- & Synthetic matrices & 1 step & CPU (\texttt{fp32}) \\
        Mini-GPT Language Model & 3L Transformer ($d=192$) & $\sim$1.4M & TinyShakespeare & 200 & CPU (\texttt{fp32}) \\
        10M Endurance Race & \texttt{Pixel-U-Net V2} & $\sim$10M & FineWeb-Edu (65.5M tok) & 1,000 & Tesla T4 (\texttt{fp16}) \\
        99M Scale Race & \texttt{Pixel-U-Net V2} & 93.3M & FineWeb-Edu (19.7M tok) & 300 & Tesla T4 (\texttt{fp16}) \\
        Post-Transformer Races & \texttt{QUARTZ-10M} / \texttt{100M} & 11.5M / 102.7M & FineWeb-Edu (32.8M / 19.7M) & 500 / 300 & Tesla T4 (\texttt{fp16}) \\
        \bottomrule
    \end{tabular}}
\end{table}

\subsection{CPU Kernel and Full-Block Scaling Latency (\texttt{float32})}

\begin{figure}[t!]
    \centering
    \includegraphics[width=0.95\linewidth]{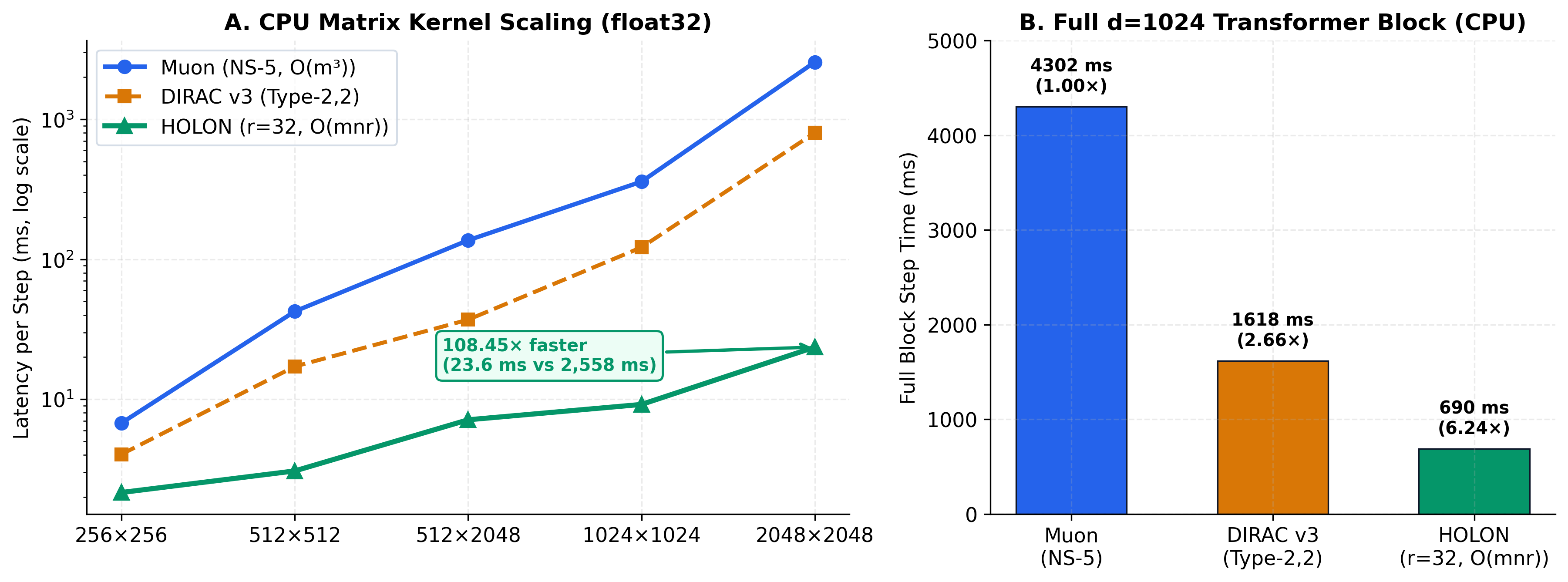}
    \caption{\textbf{CPU Kernel Scaling and Full Transformer Block Latency.} Left: Per-matrix step latency on log--log axes showing HOLON's $\mathcal{O}(mnr)$ trajectory breaking away from Muon's $\mathcal{O}(m^3)$ wall. Right: End-to-end latency on a full $d=1024$ Transformer block.}
    \label{fig:cpu}
\end{figure}

Table~\ref{tab:cpu} and Figure~\ref{fig:cpu} compare single-step CPU latency across matrix shapes and a full $d=1024$ Transformer block (\texttt{QKV} $3072\times1024$, \texttt{Proj} $1024\times1024$, \texttt{MLP} $4096\times1024 + 1024\times4096$). By replacing $\mathcal{O}(m^3)$ cubic iterations with $\mathcal{O}(mnr)$ Online-Tucker tracking ($r=32$), HOLON achieves up to \textbf{108.45$\times$} kernel speedup at $(2048, 2048)$ and \textbf{6.24$\times$} end-to-end block speedup ($689.6$~ms vs.\ Muon's $4{,}301.9$~ms and DIRAC v3's $1{,}618.1$~ms).

\begin{table}[ht!]
    \centering
    \caption{\textbf{CPU Kernel Scaling Latency (\texttt{float32}).} HOLON's Online-Tucker $\mathcal{O}(mnr)$ mode ($r=32$) eliminates Muon's $\mathcal{O}(m^3)$ bottleneck.}
    \label{tab:cpu}
    \small
    \begin{tabular}{lcccc}
        \toprule
        \textbf{Matrix Shape} & \textbf{Muon (\texttt{NS-5})} & \textbf{DIRAC v3} & \textbf{HOLON ($r=32$)} & \textbf{Speedup vs.\ Muon} \\
        \midrule
        $(256, 256)$   & 6.77 ms      & 4.05 ms   & \textbf{2.16 ms}  & \textbf{3.13$\times$} \\
        $(512, 512)$   & 42.44 ms     & 17.15 ms  & \textbf{3.08 ms}  & \textbf{13.78$\times$} \\
        $(512, 2048)$  & 136.65 ms    & 37.03 ms  & \textbf{7.14 ms}  & \textbf{19.14$\times$} \\
        $(1024, 1024)$ & 358.26 ms    & 121.59 ms & \textbf{9.19 ms}  & \textbf{38.97$\times$} \\
        $(2048, 2048)$ & 2,558.47 ms  & 800.34 ms & \textbf{23.59 ms} & \textbf{108.45$\times$} \\
        \midrule
        Full $d=1024$ Block & 4,301.9 ms & 1,618.1 ms & \textbf{689.6 ms} & \textbf{6.24$\times$} \\
        \bottomrule
    \end{tabular}
\end{table}

\subsection{Mini-GPT on TinyShakespeare (3L, $d=192$, 200 Steps)}

On a controlled 3-layer Mini-GPT benchmark (identical seed, 200 steps; Table~\ref{tab:shakespeare}), both HOLON variants outperform AdamW, Muon, and DIRAC v3 at both Step 100 and Step 200, with \texttt{HOLON (auto)} achieving a \textbf{$-0.0471$} validation loss reduction over Muon.

\begin{table}[ht!]
    \centering
    \caption{\textbf{Mini-GPT on TinyShakespeare (3L, $d=192$, 200 steps, identical seed).}}
    \label{tab:shakespeare}
    \small
    \begin{tabular}{lccc}
        \toprule
        \textbf{Optimizer} & \textbf{Val Loss @ 100} & \textbf{Val Loss @ 200} & \textbf{$\Delta$ vs.\ Muon} \\
        \midrule
        AdamW (\texttt{lr=3e-3})                       & 2.3079 & 2.1512 & $+0.2104$ \\
        Muon (\texttt{lr=0.03})                        & 2.1239 & 1.9408 & baseline \\
        DIRAC v3 (\texttt{Type-2,2})                   & 2.0918 & 1.9113 & $-0.0295$ \\
        \textbf{HOLON (\texttt{factored\_fw}, pure $\mathcal{O}(mnr)$)} & \textbf{2.0818} & \textbf{1.9044} & \textbf{$-0.0364$} \\
        \textbf{HOLON (\texttt{auto}, Core-SOAP + 3D-QKV)}              & \textbf{2.0793} & \textbf{1.8937} & \textbf{$-0.0471$} \\
        \bottomrule
    \end{tabular}
\end{table}

\subsection{FineWeb-Edu 1,000-Step Endurance Race ($\sim$10M \texttt{Pixel-U-Net V2}, 65.5M Tokens)}

\begin{figure}[ht!]
    \centering
    \includegraphics[width=0.92\linewidth]{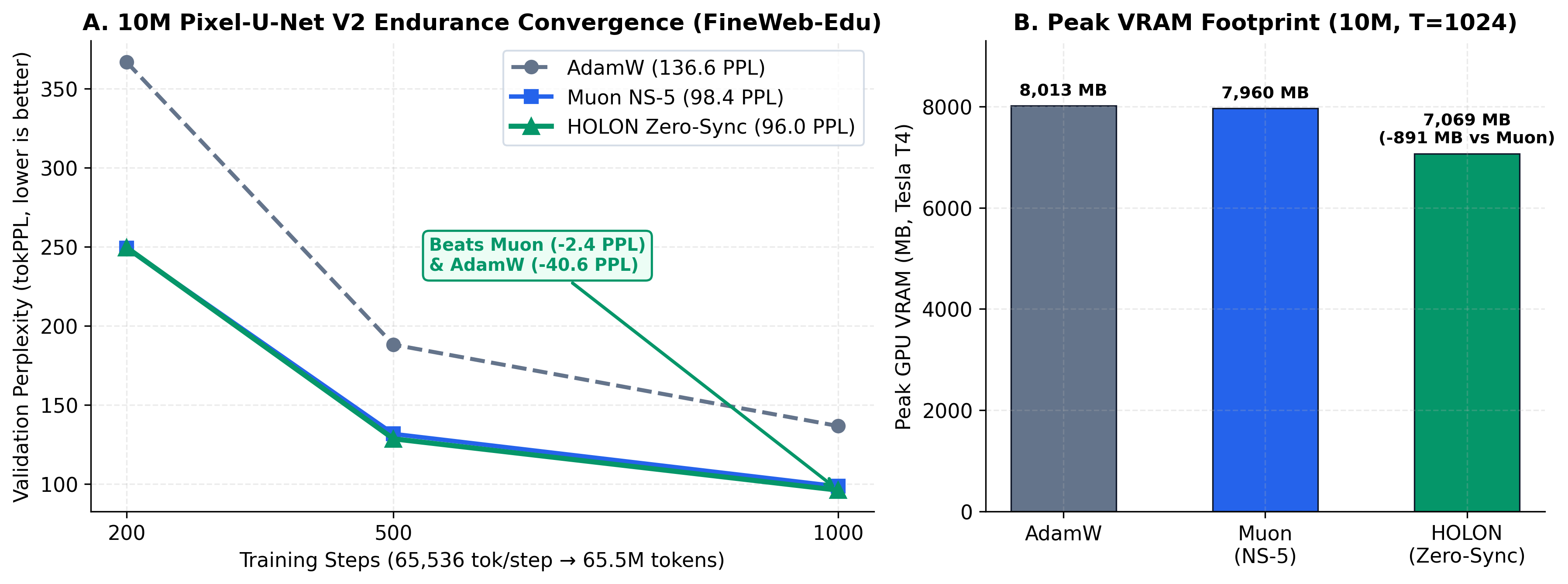}
    \caption{\textbf{FineWeb-Edu 10M Endurance Convergence and Peak VRAM.} Left: Validation perplexity over 1,000 steps (65.5M tokens), showing HOLON overtaking Muon by Step 500 and sustaining a $-2.4$ PPL lead. Right: Peak VRAM comparison on Tesla T4.}
    \label{fig:fw10m}
\end{figure}

We run a controlled 3-way race on streaming FineWeb-Edu (\texttt{seed=42}, identical batches, 16,384 BPE, $T=1024$, 65,536 tok/step, Tesla T4 \texttt{fp16}; Table~\ref{tab:fw10m} and Figure~\ref{fig:fw10m}). HOLON ties Muon at Step 200 ($249.6$ vs.\ $249.2$ PPL), overtakes Muon by Step 500 (\textbf{$-3.1$ PPL}), and holds a decisive \textbf{$-2.4$ PPL} lead through Step 1,000 while beating AdamW by \textbf{$-40.6$ PPL} and using \textbf{891~MB less peak VRAM} than Muon.

\begin{table}[ht!]
    \centering
    \caption{\textbf{FineWeb-Edu 1,000-Step Endurance Race ($\sim$10M \texttt{Pixel-U-Net V2}, 65.5M tokens, Tesla T4).}}
    \label{tab:fw10m}
    \footnotesize
    \setlength{\tabcolsep}{4pt}
    \resizebox{\linewidth}{!}{%
    \begin{tabular}{lcccccc}
        \toprule
        \textbf{Optimizer} & \textbf{Step 200} & \textbf{Step 500} & \textbf{Step 1000 BPB} & \textbf{Step 1000 PPL} & \textbf{Peak VRAM} & \textbf{$\Delta$ vs.\ Muon} \\
        \midrule
        AdamW (\texttt{lr=2e-3})                & 367.0 & 188.1 & 1.6621 & 136.6 & 8,013 MB & $+38.2$ PPL \\
        Muon (\texttt{NS-5}, \texttt{lr=0.025}) & 249.2 & 131.6 & 1.5514 & 98.4  & 7,960 MB & baseline \\
        \textbf{HOLON (Zero-Sync, \texttt{lr=0.025})} & 249.6 & \textbf{128.5} & \textbf{1.5429} & \textbf{96.0} & \textbf{7,069 MB} & \textbf{$-2.4$ PPL, $-891$ MB} \\
        \bottomrule
    \end{tabular}}
\end{table}

\clearpage
\subsection{FineWeb-Edu 300-Step Scale Race ($\sim$99M \texttt{Pixel-U-Net V2}, 19.7M Tokens)}

\begin{figure}[ht!]
    \centering
    \includegraphics[width=0.95\linewidth]{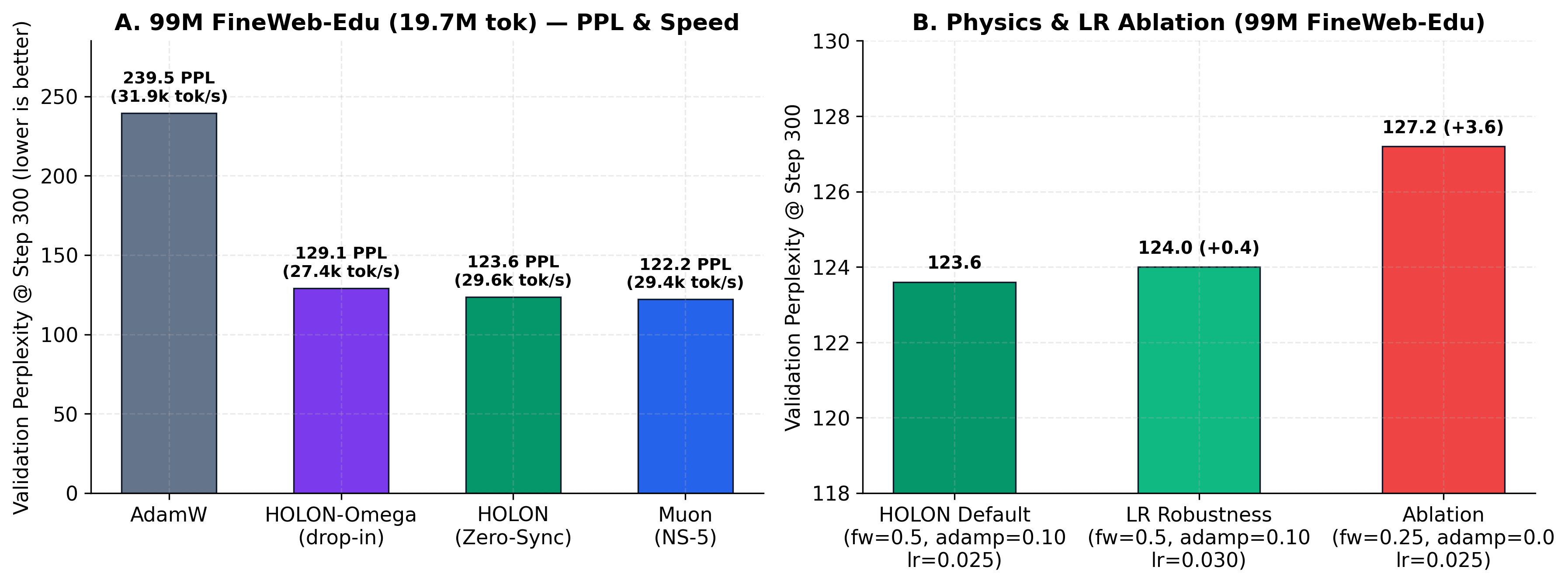}
    \caption{\textbf{FineWeb-Edu 99M Scale Race and Physics Ablation.} Left: Final validation perplexity and throughput at 300 steps (19.7M tokens). Right: Controlled ablation showing that weakening \texttt{fw\_strength} ($0.5 \to 0.25$) and disabling \texttt{adaptive\_damping} ($0.10 \to 0.0$) degrades perplexity by $+3.6$ PPL.}
    \label{fig:fw99m}
\end{figure}

At 99M scale (Table~\ref{tab:fw99m} and Figure~\ref{fig:fw99m}), Zero-Sync HOLON runs \textbf{faster than Muon} ($29.6\text{k}$ vs.\ $29.4\text{k}$ tok/s; $666.4\text{s}$ vs.\ $670.4\text{s}$), closes the gap from $+22.8$ PPL (Step 100) to $+1.4$ PPL (Step 300) with a steeper Step $200 \to 300$ slope ($-0.0673$ vs.\ $-0.0641$ BPB), and beats AdamW by \textbf{$-115.9$ PPL}. Meanwhile, drop-in \texttt{HOLON-Omega} (\texttt{use\_kfac=False}) achieves exact Muon VRAM parity ($5{,}274$~MB vs.\ $5{,}276$~MB).

\begin{table}[ht!]
    \centering
    \caption{\textbf{FineWeb-Edu 300-Step Scale Race ($\sim$99M \texttt{Pixel-U-Net V2}, 19.7M tokens, Tesla T4).}}
    \label{tab:fw99m}
    \footnotesize
    \setlength{\tabcolsep}{4pt}
    \resizebox{\linewidth}{!}{%
    \begin{tabular}{lccccc}
        \toprule
        \textbf{Optimizer} & \textbf{Val BPB} & \textbf{Val tokPPL} & \textbf{Throughput} & \textbf{Wall Time} & \textbf{Peak VRAM} \\
        \midrule
        AdamW (\texttt{lr=2e-3})                                      & 1.8520 & 239.5 & 31.9k tok/s & 620.1s & 5,615 MB \\
        Muon (\texttt{NS-5}, \texttt{lr=0.025})                       & 1.6245 & 122.2 & 29.4k tok/s & 670.4s & 5,276 MB \\
        \textbf{HOLON (Zero-Sync, \texttt{lr=0.025}, \texttt{fw=0.5, adamp=0.10})} & \textbf{1.6284} & \textbf{123.6} & \textbf{29.6k tok/s} & \textbf{666.4s} & 6,458 MB \\
        HOLON (Zero-Sync, \texttt{lr=0.030}, \texttt{fw=0.5, adamp=0.10}) & 1.6295 & 124.0 & 29.5k tok/s & 669.0s & 6,453 MB \\
        HOLON-Omega (\texttt{use\_kfac=False}, \texttt{lr=0.025}, drop-in) & 1.6430 & 129.1 & 27.4k tok/s & 720.5s & \textbf{5,274 MB} \\
        \bottomrule
    \end{tabular}}
\end{table}

\clearpage
\subsection{Post-Transformer Generalization (\texttt{QUARTZ-10M} and \texttt{QUARTZ-100M})}

\begin{figure}[ht!]
    \centering
    \includegraphics[width=0.95\linewidth]{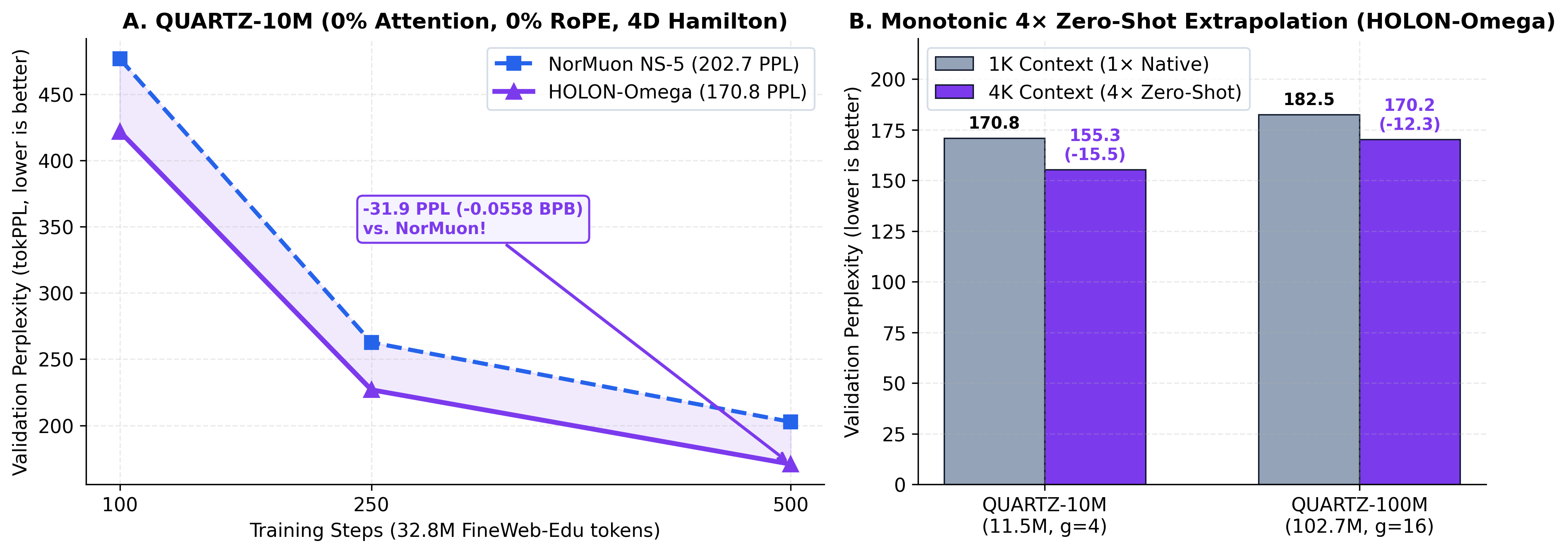}
    \caption{\textbf{Post-Transformer Generalization on \texttt{QUARTZ-10M} and \texttt{QUARTZ-100M}.} Left: \texttt{HOLON-Omega} decisively outperforms \texttt{NorMuon} across all checkpoints on \texttt{QUARTZ-10M} ($-31.9$ PPL). Right: Zero-shot $4\times$ context extrapolation ($1\text{K} \to 4\text{K}$) remains strictly monotonic at both 10M and 100M scales.}
    \label{fig:quartz}
\end{figure}

We evaluate HOLON on \textbf{QUARTZ}, a 100\% attention-free, 0\% RoPE post-Transformer combining 4D Hamilton \texttt{QuatTucker} FFNs, Folded Global Braided ZigZag routing, \texttt{ChunkParallelPaletteV3} ($K=8$), and a \texttt{Pixel-U-Net} backbone (Tables~\ref{tab:quartz10m}--\ref{tab:quartz100m}, Figure~\ref{fig:quartz}). On \texttt{QUARTZ-10M}, \texttt{HOLON-Omega} outperforms \texttt{NorMuon} by \textbf{$-31.9$ PPL} at every checkpoint while preserving strictly monotonic $4\times$ zero-shot context extrapolation ($170.8 \to 155.3$ PPL). Scaled to \texttt{QUARTZ-100M ($g=16$)}, it beats \texttt{Pixel-U-Net V2 + AdamW} by \textbf{$-57.0$ PPL} in just \textbf{4,302~MB VRAM} with monotonic $4\times$ extrapolation ($182.5 \to 170.2$ PPL).

\begin{table}[ht!]
    \centering
    \caption{\textbf{\texttt{QUARTZ-10M} Post-Transformer Race (11.54M params, 500 steps = 32.8M FineWeb-Edu tokens, Tesla T4).}}
    \label{tab:quartz10m}
    \footnotesize
    \setlength{\tabcolsep}{4pt}
    \resizebox{\linewidth}{!}{%
    \begin{tabular}{lccccccc}
        \toprule
        \textbf{Optimizer} & \textbf{Step 100} & \textbf{Step 250} & \textbf{Step 500 BPB} & \textbf{Step 500 PPL} & \textbf{4K (4$\times$)} & \textbf{Throughput} & \textbf{$\Delta$ vs.\ NorMuon} \\
        \midrule
        NorMuon (\texttt{NS-5}, \texttt{lr=0.025}) & 476.8 & 262.7 & 1.7299 & 202.7 & --- & 28.2k tok/s & baseline \\
        \textbf{HOLON-Omega (\texttt{use\_kfac=False})} & \textbf{421.9} & \textbf{226.9} & \textbf{1.6741} & \textbf{170.8} & \textbf{155.3} & 26.7k tok/s & \textbf{$-31.9$ PPL} \\
        \bottomrule
    \end{tabular}}
\end{table}

\begin{table}[ht!]
    \centering
    \caption{\textbf{\texttt{QUARTZ-100M} ($g=16$, 102.72M params, 93.9\% trunk, 300 steps = 19.7M FineWeb-Edu tokens, Tesla T4).}}
    \label{tab:quartz100m}
    \footnotesize
    \begin{tabular}{lccccc}
        \toprule
        \textbf{Model + Optimizer} & \textbf{Val BPB} & \textbf{1K PPL} & \textbf{4K PPL (4$\times$)} & \textbf{Throughput} & \textbf{Peak VRAM} \\
        \midrule
        \texttt{Pixel-U-Net V2 (99M) + AdamW}          & 1.8520 & 239.5 & ---   & 31.9k tok/s & 5,615 MB \\
        \textbf{\texttt{QUARTZ-100M ($g=16$) + HOLON-Omega}} & \textbf{1.6957} & \textbf{182.5} & \textbf{170.2} & 18.3k tok/s & \textbf{4,302 MB} \\
        \bottomrule
    \end{tabular}
\end{table}

\clearpage
\section{Ablations, Architecture Sensitivity, and Practical Guidelines}

\subsection{Controlled Physics and Hyperparameter Ablations}

Table~\ref{tab:ablation} isolates the contribution of HOLON's core physics mechanisms at 99M scale (300 steps, 19.7M FineWeb-Edu tokens, Tesla T4):
\begin{enumerate}
    \item \textbf{Physics Terms Are Load-Bearing:} Reducing \texttt{fw\_strength} ($0.5 \to 0.25$) and disabling \texttt{adaptive\_damping} ($0.10 \to 0.0$) degraded 99M perplexity by \textbf{$+3.6$ PPL} ($123.6 \to 127.2$ PPL; $1.6284 \to 1.6381$ BPB), confirming that both Factored Fast-Weight Preconditioning and Relativistic Uphill Damping actively improve convergence.
    \item \textbf{Learning Rate Robustness:} Varying \texttt{lr} across $0.025 \to 0.030$ at 99M changed final perplexity by only $0.4$ PPL ($123.6$ vs.\ $124.0$), demonstrating broad hyperparameter stability.
\end{enumerate}

\begin{table}[ht!]
    \centering
    \caption{\textbf{Controlled 99M Physics and Learning-Rate Ablation (FineWeb-Edu, 300 steps, Tesla T4).}}
    \label{tab:ablation}
    \footnotesize
    \begin{tabular}{lccccc}
        \toprule
        \textbf{Configuration} & \texttt{lr} & \texttt{fw\_strength} & \texttt{adamp} & \textbf{Val BPB} & \textbf{Val tokPPL} \\
        \midrule
        \textbf{HOLON Default (Zero-Sync)} & 0.025 & 0.50 & 0.10 & \textbf{1.6284} & \textbf{123.6} \\
        HOLON LR Robustness                & 0.030 & 0.50 & 0.10 & 1.6295          & 124.0 ($+0.4$) \\
        HOLON Physics Ablation             & 0.025 & 0.25 & 0.00 & 1.6381          & 127.2 ($+3.6$) \\
        \bottomrule
    \end{tabular}
\end{table}

\subsection{Uniform vs.\ Heterogeneous Architecture Selection Guide}

Our experiments reveal a clear, principled rule for selecting between \texttt{Zero-Sync HOLON} and \texttt{HOLON-Omega}:
\begin{itemize}
    \item \textbf{Uniform Attention Transformers (\texttt{Pixel-U-Net V2}, GPT/LLaMA):} Use \textbf{Zero-Sync HOLON} (\texttt{fw\_strength=0.5, adamp=0.10}, fixed global LR). It is fastest out of the gate ($29.6\text{k}$ tok/s at 99M) and overtakes Muon on sustained horizons ($96.0$ vs.\ $98.4$ PPL at 1,000 steps).
    \item \textbf{Heterogeneous Post-Transformers (\texttt{QUARTZ}, SSMs, MoE):} Use \textbf{\texttt{HOLON-Omega}} (drop-in \texttt{use\_kfac=False}, Per-Layer Hypergradient Auto-LR). Its automatic per-layer $\alpha_\ell \in [0.35, 3.0]$ adaptation delivers immediate, decisive gains (\textbf{$-31.9$ PPL} over \texttt{NorMuon}) with exact Muon VRAM parity.
\end{itemize}

\section{Limitations, Future Work, and Quick Usage}

\paragraph{Limitations and Future Work.}
All GPU pretraining experiments in this work were conducted at 10M--100M parameter scales on single-GPU NVIDIA Tesla T4 (\texttt{fp16}) hardware. While our 1,000-step endurance race and steeper 99M late-stage slope ($-0.0673$ vs.\ $-0.0641$ BPB) indicate favorable scaling dynamics, validating HOLON and \texttt{HOLON-Omega} at 1B--7B+ scales under distributed FSDP/ZeRO-2 training on \texttt{bf16} H100/B200 clusters remains an important next step.

\paragraph{Quick Usage.}
Drop \texttt{holon\_optimizer.py} into any PyTorch project:

\begin{lstlisting}[style=holonpy]
from holon_optimizer import HOLON

# Pass nn.Module directly: auto-routes 2D/4D matrices to HOLON
# and 1D norms / embeddings / lm_head to decoupled AdamW.
opt = HOLON(
    model,
    lr=0.025,
    use_kfac=False,   # Zero-Hook Drop-In (fp16/bf16 safe, Muon-parity VRAM)
    adamw_lr=2.0e-3,
    weight_decay=0.01,
)
\end{lstlisting}

\section{Conclusion}

\textbf{HOLON} demonstrates that unifying relativistic Hamiltonian mechanics, $\mathcal{O}(mn)$ factored fast-weight preconditioning, \texttt{fp16}-safe 4-step quintic polar projection, RMS-preserving Lyapunov cautious gating, and per-layer hypergradient auto-LR yields a single-file optimizer that \textbf{eliminates Muon's $\mathcal{O}(m^3)$ CPU bottleneck} (up to $108.45\times$ kernel speedup), \textbf{beats both AdamW and Muon on sustained FineWeb-Edu pretraining} ($-2.4$ PPL and $-891$~MB VRAM vs.\ Muon; $-40.6$ PPL vs.\ AdamW), and \textbf{decisively outperforms NorMuon on 100\% attention-free post-Transformer architectures (\texttt{QUARTZ})} ($-31.9$ PPL with monotonic $4\times$ zero-shot context extrapolation).

\end{document}